\pdfoutput=1
\documentclass[conference]{IEEEtran}
\IEEEoverridecommandlockouts

\usepackage{cite}
\usepackage{amsmath,amssymb,amsfonts}
\usepackage{algorithmic}
\usepackage{graphicx}
\usepackage{textcomp}
\usepackage{xcolor}
\def\BibTeX{{\rm B\kern-.05em{\sc i\kern-.025em b}\kern-.08em
    T\kern-.1667em\lower.7ex\hbox{E}\kern-.125emX}}

\usepackage{url}
\usepackage{listings}
\usepackage{caption}
\usepackage{booktabs}

\definecolor{red}{rgb}{0.6,0,0} 
\definecolor{blue}{rgb}{0,0,0.6}
\definecolor{green}{rgb}{0,0.8,0}
\definecolor{cyan}{rgb}{0.0,0.6,0.6}
\definecolor{cloudwhite}{rgb}{0.9412, 0.9608, 0.8471}
\usepackage{xparse}

\lstdefinelanguage{python}{
    morekeywords={def, return, class, if, elif, else, try, except, finally,
        for, while, break, continue, pass, with, as, lambda, import, from,
        global, nonlocal, assert, yield, raise, True, False, None, self},
    sensitive=true,
    morecomment=[l]{\#},
    morestring=[b]',
    morestring=[b]",
}

\lstnewenvironment{pythoncode}{
  \lstset{
    language=python,
    basicstyle=\footnotesize\ttfamily,
    numbers=left,
    numberstyle=\tiny,
    numbersep=5pt,
    tabsize=4,
    breaklines=true,
    frame=b,
    showstringspaces=false,
    showtabs=false,
    keywordstyle=\color{cyan},
    commentstyle=\color{green!50!black},
    stringstyle=\color{blue},
    backgroundcolor=\color{cloudwhite},
    xleftmargin=17pt,
    framexleftmargin=17pt,
    framexrightmargin=5pt,
    framexbottommargin=4pt,
  }
}{}

\usepackage{caption}
\usepackage{subcaption}

\usepackage[T1]{fontenc}%

\begin{document}

\title{A Transformer-Based Architecture for Reinforcement Learning in Tales of Tribute

\thanks{This research was supported in part by the National Science Centre, Poland, under project number 2021/41/B/ST6/03691 (Jakub Kowalski). 
} 
}

\author{
    \IEEEauthorblockN{Dominik Budzki}
    \IEEEauthorblockA{\textit{Institute of Computer Science, University of Wroc{\l}aw} \\
    dominik.budzki@gmail.com}
\and
    \IEEEauthorblockN{Jakub Kowalski}
    \IEEEauthorblockA{\textit{Institute of Computer Science, University of Wroc{\l}aw} \\
    jakub.kowalski@cs.uni.wroc.pl}
}

\maketitle

\begin{abstract}

Collectible Card Games (CCGs) are challenging environments for Artificial Intelligence due to hidden information, stochastic card draws, large action spaces, and long-term strategic dependencies. This paper presents the reinforcement learning agent for CCG that employs a transformer-based architecture to reason over embedded representations of game states and legal actions. Our experimental domain is Scripts of Tribute, a computational framework used in the Tales of Tribute AI Competition, organized annually with the IEEE Conference on Games. Experimental results show that our agent outperforms previously published purely neural-network-based agent for this game, and achieves competitive performance against strong search-based agents. This indicates that transformer-based reinforcement learning is a promising direction for Tales of Tribute and similar CCG environments.

\end{abstract}


\section{Introduction }

Card games are a canonical domain for decision-making algorithms under imperfect information.
Classic card games \cite{parlett2009penguin}, incorporating hidden hands, stochastic draws, large game trees, and progressively revealed knowledge, have been widely used as research testbeds, with notable results achieved in, e.g., Bridge \cite{nukkai2022nook}, Dou Dizhu \cite{zha2021douzero}, Skat \cite{buro2009improving}, and Poker  \cite{bowling2015heads,brown2018superhuman}.
A broadly understood genre of Collectible Card Games (CCGs) goes even further, operating on even larger state spaces, with multi-action turns, and introducing additional challenges such as deck building, game balancing, and player assistance \cite{hoover2020many}.

In recent years, several CCG-related challenges have been proposed as AI competitions, with the goal of motivating research in the domain. 
The \emph{AAIA’17 Data Mining Challenge: Helping AI to Play Hearthstone}  focused on predicting win chances of a player, based on single game state data \cite{janusz2017helping}.
The \emph{Hearthstone AI Competition} was held from 2018 to 2020, at the IEEE Conference on Games \cite{dockhorn2019introducing}. 
The \emph{Strategy Card Game AI Competition}, organized from 2019 to 2022, was based on a small CCG, \emph{Legends of Code and Magic}, designed specifically for research purposes \cite{Kowalski2023SummarizingStrategy}.

The latest challenge, \emph{Tales of Tribute AI Competition} (TOTAIC), also co-located with the IEEE Conference on Games, was introduced in 2023, and it has been running since then \cite{Kowalski2024IntroducingTales}.
It features Tales of Tribute (TOT), a two-player deck-building card game released in 2022 as an expansion to the popular MMO RPG game \textit{The Elder Scrolls Online} (ESO), developed by ZeniMax Online Studios and published by Bethesda Softworks.
The game remains relatively small in CCG standards, but is based on the Dominion-like deck building \cite{Heijden2014AnAnalysis} with a randomized pool of cards to buy, and multiple additional mechanics.
For example, the game allows players to vote which four of the available several decks to use, all of which differ in playstyle and impact the gameplay in a different way. 
As a result, the game poses a unique challenge combining a need for local maximization and opponent denial with the equally important aspect of long-term planning.

So far, successful game-playing approaches for TOTAIC have used search-based algorithms, with evaluation functions that typically combine handcrafted features with weights learned by evolution or machine learning \cite{ImplementingMCTSAgentforToT,Stochel2024Implementing}. 
The only so far published solutions based on reinforcement learning are: \cite{SorensenToT}, where the author trains three Ensemble Tree Models via self-play to serve as an evaluation function for MCTS, and \cite{lashmet2025training}, where the authors propose an agent based entirely on Proximal Policy Optimization (PPO). %

In this paper, we present a Tales of Tribute agent based fully on a Neural Network model and using Reinforcement Learning techniques, capable of competitive play against good search-based agents.
In particular, the main contribution of this work is the development of a reinforcement-learning CCG agent based on a transformer architecture. Experimental results indicate that its strength is comparable to the third-place winner from the 2024 Tales of Tribute AI Competition. Given that the competition is strongly dominated by search-based agents (in 2025, the best non-search-based bot ranked 7th), we consider this a good result.
We also present the main findings from our game data analysis, which improve understanding of the game's balance and can be used by successor approaches to beat the game.
Source code of this project is open and available via an online repository\footnote{Project repository: \url{https://github.com/Ematerasu/VeiNet}}.

Note that, because the organizations of TOTAIC in each edition change the available decks and update cards according to the official ESO patches, agents from different editions are not directly comparable, as there are no fair conditions under which they can play against each other. Thus, for learning agents, the entire learning process would have to be repeated to evaluate against a batch of agents from a different year.

\section{Background}

\subsection{Tales of Tribute}

TOTAIC is run using \emph{Scripts of Tribute}\footnote{Scripts of Tribute repository: \url{https://github.com/ScriptsOfTribute/}} (SoT), a Tales of Tribute Simulator written in .Net C\#. The latest version of the environment allows writing agents in languages other than C\# via the gRPC protocol; in particular, Python is supported to make it easier to create NN-based programs.

\begin{figure}[htbp]
  \centering
  \includegraphics[width=1.0\linewidth]{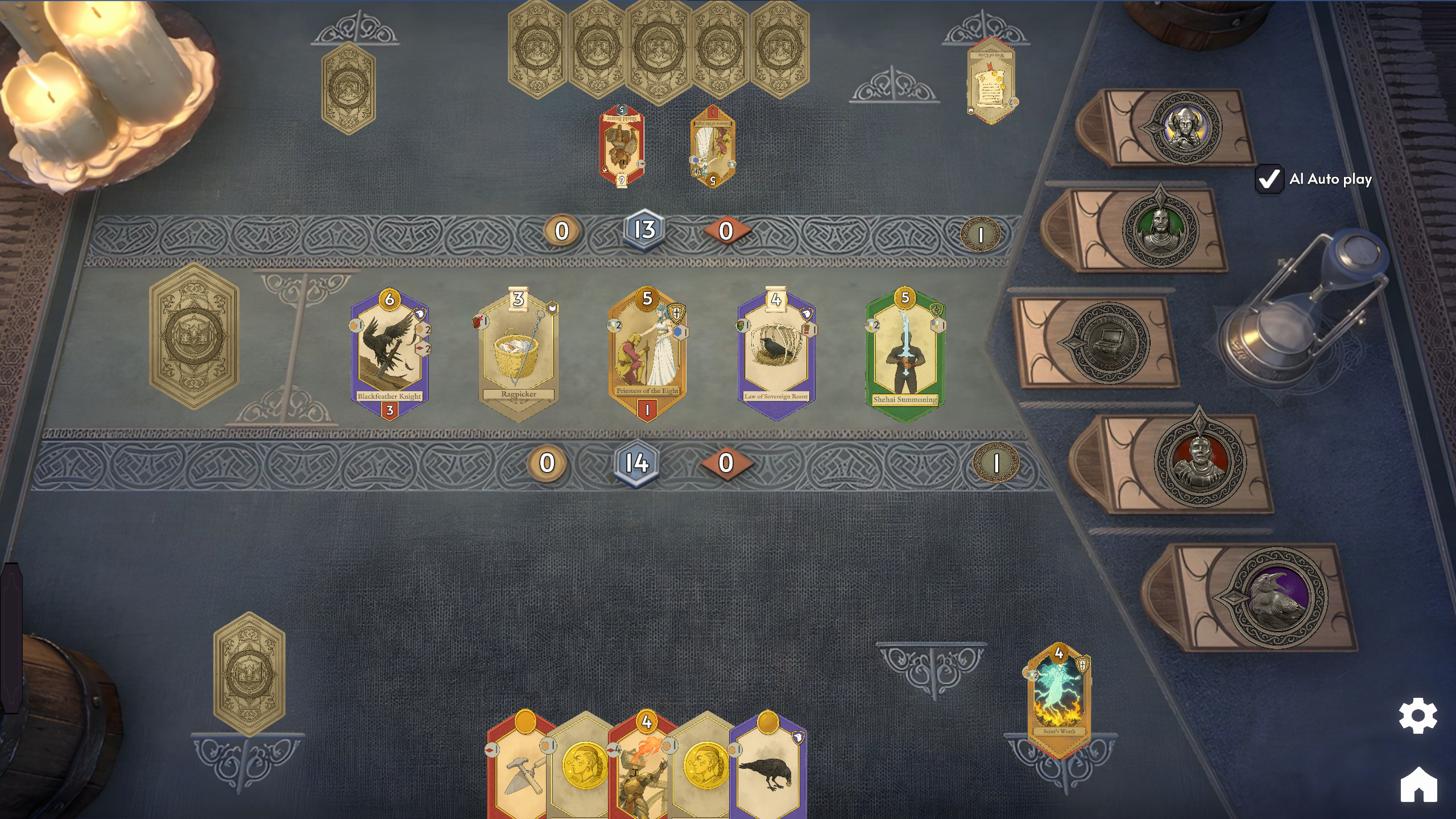}
  \caption{GUI of Scripts of Tribute human vs AI gameplay}
  \label{fig:gui}
\end{figure}

The game visualization is presented in Figure~\ref{fig:gui}. The central concept of the Tales of Tribute is deckbuilding. 
Every game is played with four decks, each player choosing two of them from the predefined pool of allowed decks (depending on the edition of the competition).  Then, both players start with identical decks, and they acquire additional cards by buying them from the shared pool called \emph{Tavern} (center row of five cards). As the decks rotate, acquired cards come into play in some subsequent turn.

There are three main resources in the game: \textit{coins}, mainly used for buying cards from the tavern, \textit{prestige}, acquiring which is a winning condition, and \textit{power}, which can be used for fighting or converted into prestige.

\begin{figure}
    \centering
    \begin{subfigure}[b]{0.48\linewidth}
        \centering
        \includegraphics[width=0.7\linewidth]{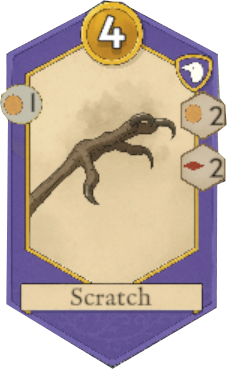}
        \caption{Duke of Crows deck. Action. Cost: 4 coins. Play effect: gain~1 coin. Combo 2 effect: gain 2 coins and 2 power. \\ \\}
    \end{subfigure}
    \hfill
    \begin{subfigure}[b]{0.48\linewidth}
        \centering
        \includegraphics[width=0.7\linewidth]{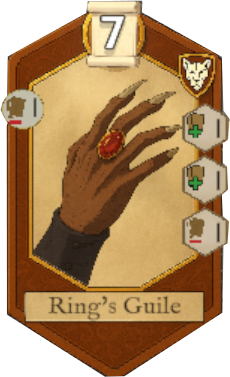}
        \caption{Rajhin deck. Contract action. Cost: 7 coins. Play effect: opponent discards 1 card. Combo 2 effect: draw 1 card. Combo 3 effect: draw 1 card and opponent discards 1 card.}
    \end{subfigure}
    
    \caption{Example cards} 
    \label{fig:cards}
\end{figure}

Playing cards may provide these resources or many other effects, e.g., draw a card from your draw pile, remove some cards from the tavern, reduce opponent's prestige, etc. Many of the cards support \textit{combo effects} -- which are applied only if multiple cards from the same deck were played this turn.
Example cards have been presented in Figure~\ref{fig:cards}.

When a deck is chosen to play, it comes with a 
\textit{Patron}. Each patron has a special effect that can be activated at a cost.
For example, Hlaalu patron sacrifices a card to gain prestige equal to the card’s cost minus 1. Also, based on the players' activations, patrons can favor some player or remain neutral. If all patrons favor one player, they instantly win, regardless of the current prestige balance. Otherwise, the first player reaching 40 prestige, which is not beaten by the opponent in their next turn, wins.

The game supports more mechanics and concepts, such as \textit{contract cards} (played immediately, and not acquired to player's deck) \textit{agents} (cards that, after play, stay on board until defeated), and always-neutral \textit{Treasure} patron allowing to change any card into one making coins.
For the comprehensive description of the game rules, we refer to \cite{Kowalski2024IntroducingTales} and the competition website.

\subsection{Collectible Card Games  AI}

In addition to the research already referenced on Tales of Tribute, some related work on other CCG-related domains, usually competition-driven, also merits mention. Most of the successful game-playing agents in this domain are a mix of search algorithms with evaluation functions, often provided by some form of neural networks.

In Hearthstone, MCTS has been combined with supervised value estimation \cite{swiechowski2018improving} and further enhanced with domain-specific search improvements \cite{choe2019enhancing}. A more classical approach, with coevolution applied to a feature-based evaluation function, has been presented in \cite{garcia2020optimizing}.

In Legends of Code and Magic, given the very short time limits (50ms) and CodinGame origin of the competition, most of the contributions focus on small, search-based fast programs using e.g. Online Evolutionary Planning \cite{montoliu2020efficient}. Also, much of the research focuses on the drafting part, which, featuring arena format, was original for the game \cite{Vieira2022Exploring,Kowalski2020EvolutionaryApproach}.

A fairly recent spectacular success was winning against the top 10 human players of the official Hearthstone League in China \cite{Xiao2023MasteringHS}. The agent used an end-to-end policy trained with deep reinforcement learning and optimistic smooth fictitious play, employing a complex network architecture that included Long Short-Term Memory blocks.
A very similar approach dominated the last Legends of Code and Magic competition~\cite{Xi2023MasteringSC}. Yet, for this simpler game, this winning agent has been found to be exploitable by behaviour cloning combined with PPO \cite{haluska2024learning}.

Regarding Dominion, the game conceptually closest to TOT, the research is mainly focused on game balancing and strategy discovery, but game-playing approaches, especially using Deep Reinforcement Learning, are also published \cite{gerigk2023playing}.

\section{Data Analysis }
Data processing starts with the collection of game logs, generated running matches between the two instances of the strongest agent from the 2024 IEEE CoG Tales of Tribute AI Competition: \emph{BestMCTS3} \cite{ImplementingMCTSAgentforToT}. To ensure an even distribution of decks and cards across the dataset, the  \texttt{SelectPatron} method was modified to choose a patron randomly.

A small command-line application was implemented to perform 10,000 games in this manner and to collect data on every move and every match outcome. As a result, two datasets were created: \texttt{turns\_dataset} (described in Table~\ref{tab:turns_schema}) and \texttt{game\_results} (described in Table~\ref{tab:game_results_schema}), both converted from \emph{JSON} format to \emph{parquet} format to optimize memory usage.

\begin{table}[htbp]
\centering
\caption{Schema of the \texttt{turns\_dataset} table}
\label{tab:turns_schema}
\begin{tabular}{|l|l|p{4.25cm}|}
\hline
\textbf{Column name} & \textbf{Type} & \textbf{Description} \\
\hline
\texttt{GameId} & string & Unique identifier of the game, shared across all its turns. \\
\texttt{Seed} & int & Seed used to initialize the game. \\
\texttt{GamePhase} & string & Current phase of the game, based on agent's internal logic.\\ %
\texttt{TurnIdx} & int & Turn number. \\ %
\texttt{MoveNumber} & int & Ordering number of the move within the current turn. \\
\texttt{ActivePlayer} & int & ID (0 or 1) of the current player. \\ %
\texttt{State} & dict (JSON) & Game state snapshot before the move, including zones, coins, agents, etc. \\
\texttt{LegalMoves} & list of dicts & All legal moves available to the agent in the given state. \\
\texttt{Chosen} & int & Index of the move selected by the agent. \\
\texttt{NonObvious} & bool & \texttt{False} if this move is always good and has no downsides and tradeoffs (e.g., Play card that gives 2 coins). \\
\hline
\end{tabular}
\end{table}

\begin{table}[htbp]
\centering
\caption{Schema of the \texttt{game\_results} table}
\label{tab:game_results_schema}
\begin{tabular}{|l|l|p{4.1cm}|}
\hline
\textbf{Column name} & \textbf{Type} & \textbf{Description} \\
\hline
\texttt{type} & string & Type of the log record, typically \texttt{"game\_end"}. \\
\texttt{game\_id} & string & Unique game ID, shared across related records. \\
\texttt{seed} & int & Random seed used to initialize the game. \\
\texttt{start\_utc} & string & Start time of the game (UTC, ISO format). \\
\texttt{duration\_ms} & float & Total game duration in milliseconds. \\
\texttt{players} & dict & Dictionary with bot names and their selected decks. \\
\texttt{turns} & int & Number of turns played. \\
\texttt{winner} & int & ID of the winning player (0 or 1). \\
\texttt{end\_reason} & int & Code representing why the game ended. \\
\texttt{victory\_condition} & int & Type of win (e.g., Prestige, Combo). \\
\texttt{prestige\_diff} & float & Final prestige point difference. \\
\texttt{prestige\_p1} & int & Final prestige score of Player 1. \\
\texttt{prestige\_p2} & int & Final prestige score of Player 2. \\
\texttt{patrons\_state} & dict & Final state of patrons (favor). \\
\texttt{engine\_error} & string & Message if crash occurred;  \\
 &  or null &  null otherwise. \\
\hline
\end{tabular}
\end{table}

\subsection{Card usage and weighted win rate analysis}
One of the most important features we can extract from card data is their strength, preferably represented by one floating-point number describing the normalized strength of a card. Such a value can then be embedded directly into the card's feature in our model. (A similar consideration is required for the game-balancing task \cite{deSilva2019evolving}, so the approaches are similar.)

First idea here is to use the card's win rate, meaning the ratio between the number of games where the card was in the winning player's deck and the number of games this card was part of. However, this metric introduces false bias where cards that did not truly contribute to the victory get fake victory points. Such an example can be \emph{Black Sacrament} card, which is often bought in the tavern to see what the next card is in the Tavern, and does not provide much help since the enemy had no agents on the board. At the same time, using pure card statistics as a metric does not account for the game context and is difficult to define as well.

A better way to approach this is using \emph{Weighted Win Rate}, dividing the sum of weighted win scores by the sum of play ratios, which puts emphasis on how much given cards contributed to the victory. The formula is:
\begin{equation}
\text{WWR}_c =
\frac{\sum_{i \in P(c)} (\text{play ratio}_{c,i} \cdot \text{win}_i)}{\sum_{i \in P(c)} \text{play ratio}_{c,i}}
\end{equation}

where
\begin{itemize}
    \item WWR$_c$ -- weighted win rate for card \emph{c},
    \item $P(c)$ -- set of games in which \emph{c} was played,
    \item play ratio$_{c,i}$ -- for game \emph{i}, amount of times \emph{c} was played divided by amount of all cards usages,
    \item win$_i$ -- 1 if the player won game $i$, 0 otherwise.
\end{itemize}

\begin{figure}[htbp]
  \centering
  \includegraphics[width=1.0\linewidth]{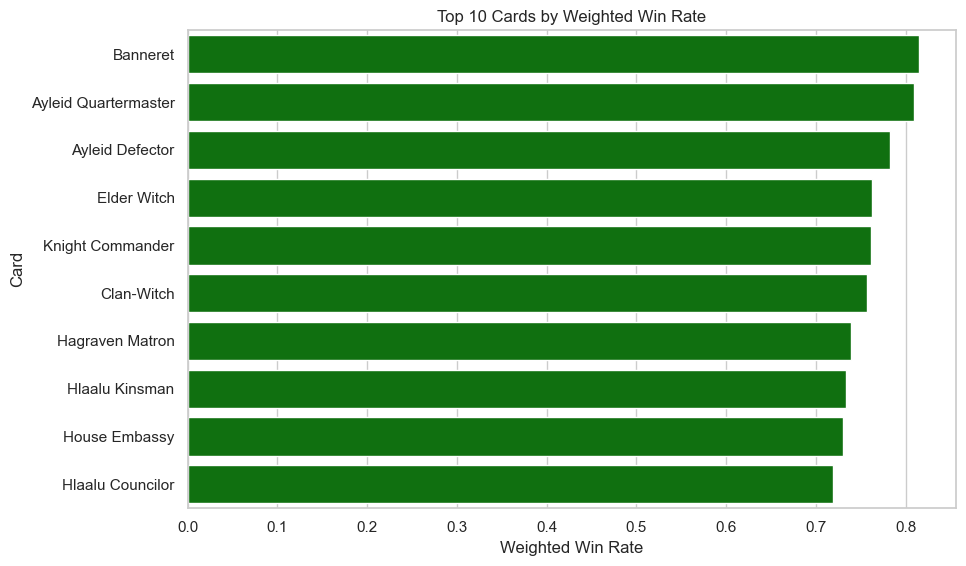}
  \caption{Strongest cards based on Weighted Win Rate}
  \label{fig:wwr}
\end{figure}

\begin{figure}[htbp]
  \centering
  \includegraphics[width=1.0\linewidth]{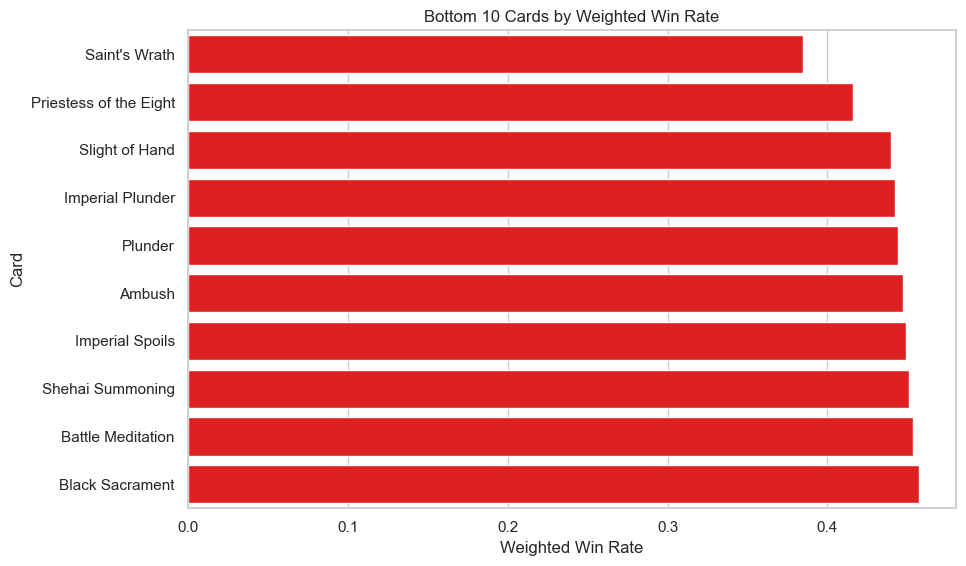}
  \caption{Weakest cards based on Weighted Win Rate}
  \label{fig:wwr_bot}
\end{figure}

\emph{Weighted Win Rate} gives much more reliable information about a card's strength and, at the same time, gives value in continuous format ranging from 0.0 to 1.0. 
Our findings regarding best- and worst-performing cards in Tales of Tribute regarding WWR are presented in Figures~\ref{fig:wwr} and \ref{fig:wwr_bot} respectively.  
Although this is not a fully accurate measure of card strength (which would require a much more complex approach involving context analysis or defining a metric such as \emph{Win Probability Added} at the moment the card is bought) this formula is sufficient for our purpose, as it is used only as an auxiliary feature, and we only aim to enhance the neural network model with helpful card-level information.

\subsection{Deck analysis}
Usually, in games with \emph{drafting} phase, players tend to define the theme of each option and find counter-themes to them. While this intuition also applies to \emph{Tales of Tribute}, its effectiveness is limited as the game is significantly defined by the \emph{Tavern}, introducing variance between matches. Even if a player selects particular two decks during the draft, the actual gameplay may revolve around cards from decks their opponent chose, depending on how the shared tavern is shuffled. As a result, defining meaningful metrics that reflect the true impact of each deck is non-trivial, as they must be useful during the learning process as well. 

To overcome this limitation, we propose a different metric that emphasizes the player's decisions throughout the game rather than the draft choice. We introduce the concept of \emph{Dominant Deck Win Rate}, which considers whether the winning player's deck was primarily composed of cards from a single patron. The threshold, set at over 40\% of the final deck, was selected as the highest value with a reasonable amount of games. The threshold of 50\% had not enough data to make this metric reliable. This approach allows us not only to analyze the game itself from a game-balance perspective but also to obtain valuable information that we can incorporate into our reward function during the Reinforcement Learning process.

\begin{figure}[htbp]
  \centering
  \includegraphics[width=1.0\linewidth]{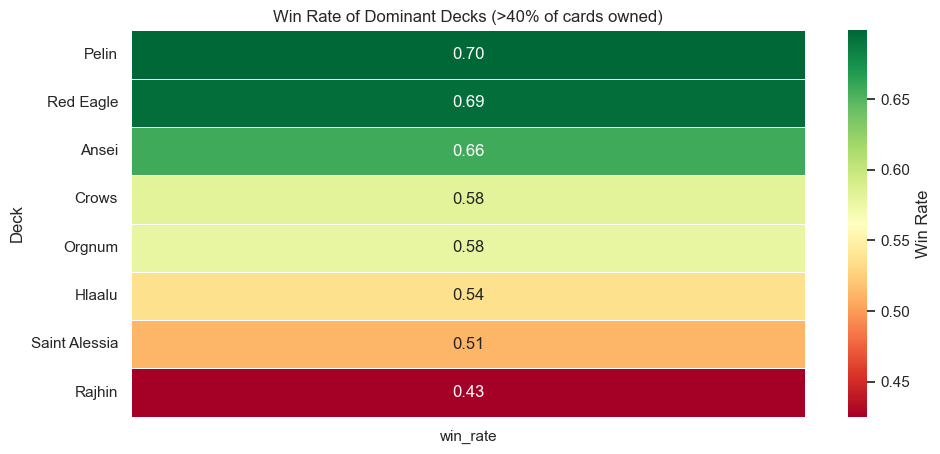}
  \caption{Dominant decks sorted by win rate value}%
  \label{fig:dominant_deck_wr}
\end{figure}

In Figure~\ref {fig:dominant_deck_wr}, it is clear that collecting \emph{Pelin} and \emph{Red Eagle} cards is beneficial, while ownership of many \emph{Rajhin} cards at the end of the game gives worse results. To encourage the agent to follow these trends without becoming too biased, we design a reward bonus that activates when more than 40\% of the final deck comes from one of the top three most dominant patrons, which hold clear benefits. Additionally, we add this bonus for collecting \emph{Crows} deck as well, because it matches its theme and shows solid results as well. This way, the model is guided towards strong strategies without blocking exploration.

\subsection{Feature-based card embeddings}
In order to provide the agent with a reliable representation of cards, we decided to build a separate encoder dedicated to card features. First argument for such an approach is to decouple the representation learning of cards from the rest of the model, which improves modularity. This way, it is easier to debug in the early stage of development. Secondly, having card embeddings as a separate module makes it straightforward to inspect and visualize them to verify whether similar cards are placed close together in the learned space.

The input to the encoder is combined data of basic numeric features of the card (e.g., \emph{cost}, \emph{health}), categorical information on the deck's identifier, and a set of one-hot coded features representing the set of the card's effects. We obtain a 56-dimensional input vector per card. A small feedforward encoder projects these features into a 64-dimensional embedding. The encoder consists of three fully connected layers with ReLU activations, gradually reducing the feature size to the latent space, while the decoder reconstructs the original input from the internal representation for training. 

The autoencoder was trained using mean squared error loss with the Adam optimizer (learning rate equal to 0.001) for 500 epochs. The training converged quickly, with the loss on reconstructed vectors falling below 0.001. These embeddings are later used as inputs to the main agent's model.  
Visualizing the embeddings on a t-SNE plot showed that the learned embeddings group similar cards together; in particular, cards from the same deck are more similar, which is typical of CCGs like Tales of Tribute.

\section{VeiNet Agent }

We introduce a custom neural network-based agent named \textbf{Vei}, based on an architecture called \textbf{VeiNet}. While the name was originally chosen for ease of reference when discussing the project, as a distinct name makes it more convenient to refer to the agent during development and analysis, it can also be read as an acronym for \emph{Vectorized Embedded Intelligence}, reflecting its core mechanism: reasoning over embedded representation of cards, game state, and legal actions.

The idea behind \emph{VeiNet} is to use dot-product scoring between the encoded state vector and embeddings of all legal moves, producing logits for scoring each move from the list in the context of the current game state.

\subsection{Input encoding}
According to the TOT framework, in the \emph{Play} method, the agent is given a \emph{Game State} object and a list of \emph{Move} objects that are currently legal. As these objects are not properly formatted to use out-of-the-box in the network, two small encoding classes were implemented for this purpose.

\subsubsection{Game state encoder}
The state encoder takes raw \emph{Game State} and transforms it into \emph{StateTensor} object, which is a \emph{TypedDict} formed of \emph{Tensors} from the \emph{PyTorch} module. For each group of cards (e.g., hand, tavern), card embeddings of size 64 are concatenated with a value of \emph{Weighted Win Rate} of that card. This results in a 65-dimensional vector for each card. Agents are also augmented with two additional values: the current health status and a binary activation state.

\emph{Scalars} tensor contains basic information on resources of both players and their patron calls. \emph{Phase} and \emph{Choice Followup} tensors are categorized values of ToT enums \texttt{BoardState} and \texttt{ChoiceFollowUp} respectively.

Custom addition to the received game state is \emph{deck\_pct}, representing the share of cards owned from each available patron deck. This feature encourages the model to favor and collect cards from \emph{dominant decks}, defined in the previous section, as we will reward the model for that during the learning process. Despite its simplicity, this approach has shown a positive impact on the agent's win rate.

The \emph{StateTensors} object is later passed as an argument to the model's \texttt{forward} method. Using \emph{TypedDict} as the base proved helpful, as it provides simple, fast serialization to JSON objects that we can reliably pass between \emph{Self-Play} and \emph{Learning} processes.

\subsubsection{Move encoder}
During the early experiments, there was an idea to define an encoder for moves separately, as there is a finite number of moves in the Tales of Tribute, similarly to the card representation we acquired earlier. However, it was quickly noticed that move interpretation is heavily dependent on the game state context -- for example, invoking the \emph{Red Eagle}'s power gives the player a simple card draw in one game state, but in another state, this move wins the game by obtaining the favor of all patrons.

As a result, we introduce a \texttt{MoveEncoder} module that will be trained throughout the process. This encoder receives raw \emph{Move} objects and transforms them into a vector of dimension 256.
The move encoder starts by combining several pieces of information about the move:
\begin{itemize}
    \item a learnable embedding for the move type (e.g., \texttt{PLAY\_CARD}, \texttt{CALL\_PATRON}, \texttt{MAKE\_CHOICE}),
    \item an optional card embedding if the move refers to a card,
    \item an optional learnable patron embedding in case of patron-related moves,
    \item an optional embedding of card if it is a \emph{card choice} or learnable embedding for effects available in the choices,
    \item a binary flag used to mark attacking moves.
\end{itemize}

These components are concatenated and passed through a two-layer forward network with one ReLU activation layer to obtain the final representation. The encoder is used in both live gameplay and the learning setup, supporting two input formats, because during the learning process, we work on logged objects rather than those defined in the \texttt{scripts-of-tribute} package.

By using the \texttt{MoveEncoder} module together with the \textbf{VeiNet} model, we allow the agent to adapt its internal representation of moves based on experience and signals provided during learning. 

\subsection{Architecture overview}
The design of the model was inspired by intuition and self-experience gained while playing \emph{Tales of Tribute}. It was observed that when making a decision, we tend to analyze the board by decomposing it into components such as the hand, the tavern, and the current state of patrons. We assess each of these areas in the context of the others to determine our goal for the turn. For example, when choosing between gaining power or coins from \emph{Choice} effect, we consider available cards in the tavern, our current coin amount, and whether we can leverage patron powers using our potential power amount. 

Following this reasoning, each part of the board (\emph{StateTensors}) can be seen as an element in a set -- without ordering. Since their meanings depend heavily on context, we needed a model that could jointly reason over these components. The transformer model, with its multi-head self-attention \cite{vaswani2017attention}, seemed a well-suited choice for this task. Unlike the traditional MLP used in the previous approach, which processes flattened inputs, attention layers enable our model to dynamically focus on the most salient aspects of the current game state.

\subsubsection{Pooling}
Each of the card zones, such as \emph{hand}, \emph{cooldown pile}, or \emph{tavern} is represented initially as a set of card embeddings. However, these sets may vary in size, and they must be aggregated into a fixed-size vector that will be passed to the model. A common approach in that case is mean pooling, which, while simple to implement, may introduce a loss of contextual information because a given set of cards can have a completely different meaning depending on their zone. To enable our model to learn these strategies, we employ a simplified version of \emph{Pooling by Multihead Attention} (\emph{PMA}), introduced in \emph{SetTransformer}~\cite{lee2019set}.

This \emph{SetPool} aggregates a set of cards into a 256-dimensional vector by using a learnable \emph{seed} vector. This seed attends over the input set via multihead attention, producing a representation that captures zone-aware data for the provided cards. Unlike the full \emph{PMA} block described in the cited article, our version omits the feed-forward network and the residual connection, yielding lightweight, fast pooling suitable for the \emph{Vei} use case.

\begin{figure}[htbp]
  \centering
  \includegraphics[width=1.0\linewidth]{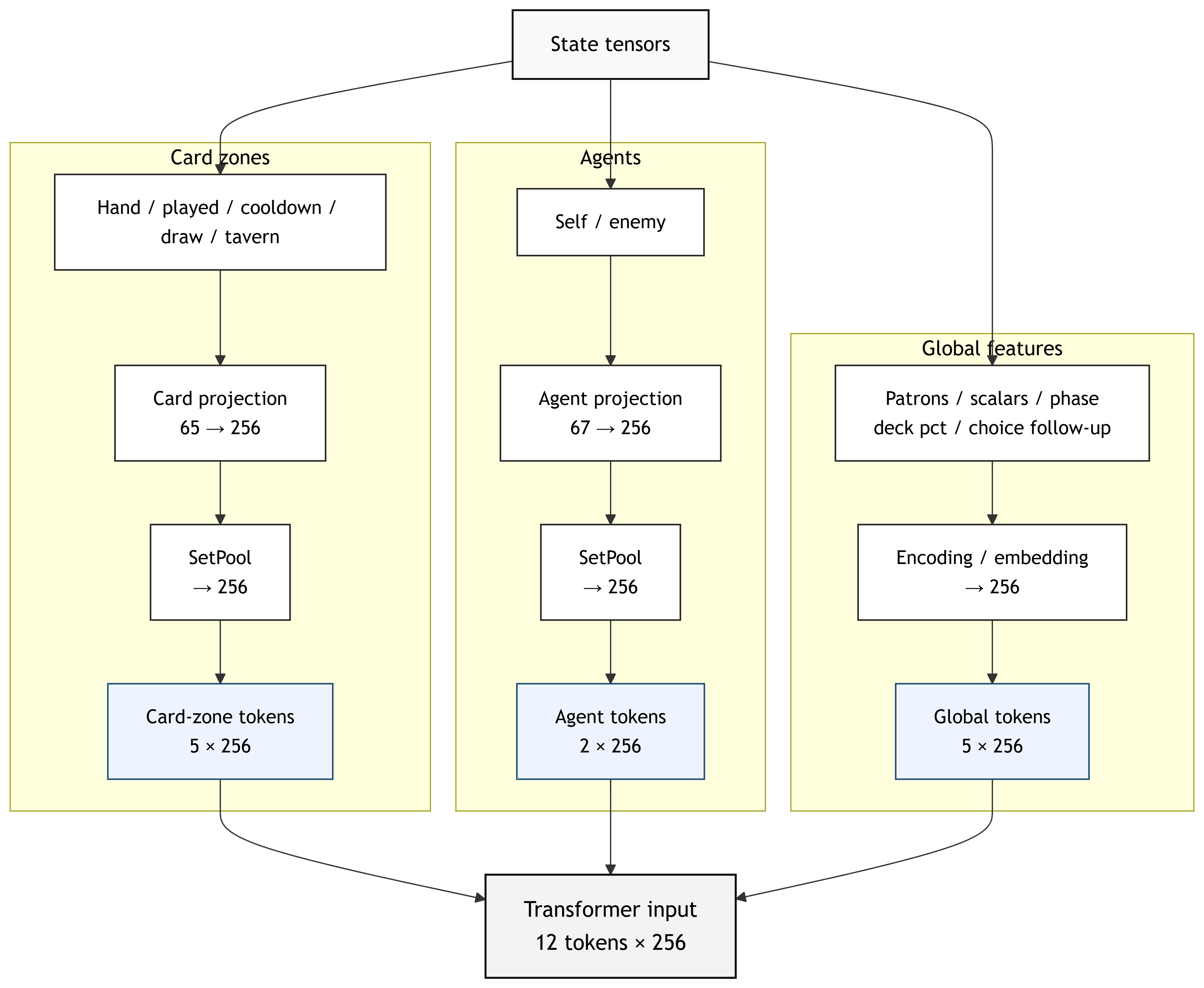}
  \caption{First stage of \emph{VeiNet} pipeline}
  \label{fig:statetensor}
\end{figure}

\subsubsection{Main model}
Once the agent receives an \emph{StateTensors} object, it first applies a linear projection to each component to map it into a 256-dimensional space. We then perform \emph{SetPool} aggregation over the card sets. Afterward, we obtain twelve 256-dimensional tokens, which we normalize using LayerNorm. This part of the pipeline is illustrated in the Figure~\ref{fig:statetensor}. The tokens are stacked into an input to the Transformer Encoder, which is the heart of the model, defined as two layers of eight-headed \emph{TransformerEncoderLayer} with \emph{GELU} activation.

\begin{figure}[!htbp]
  \centering
  \includegraphics[width=0.7\linewidth]{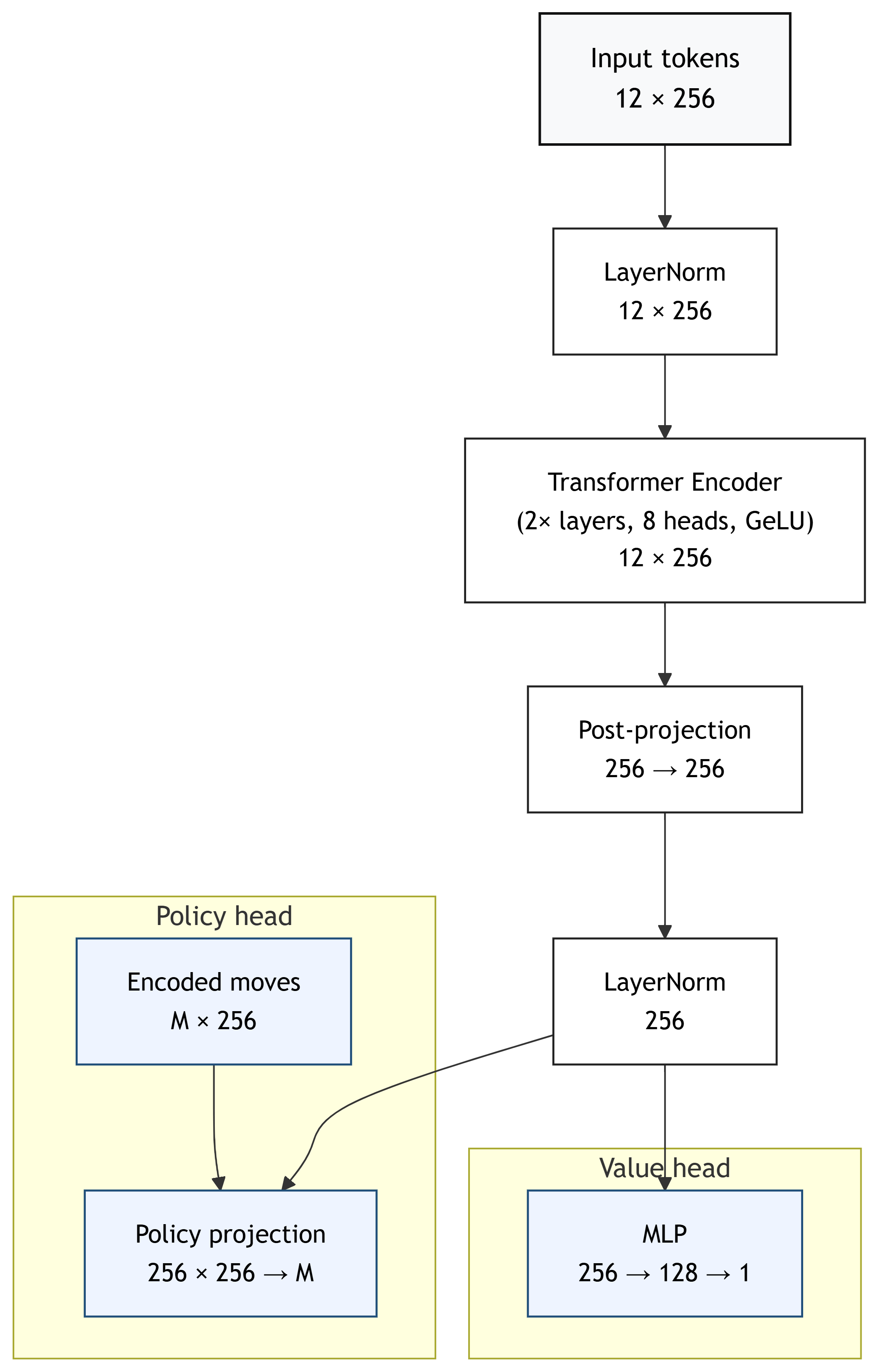}
  \caption{Second stage of \emph{VeiNet} pipeline}
  \label{fig:transformer}
\end{figure}

The output of the Transformer is then projected through a single linear layer and normalized. This output is then passed to the \emph{policy head}, which produces logits to score encoded move vectors, provided as the second argument to the \texttt{forward} method, as visualized in Figure~\ref {fig:transformer}. 

Importantly, \emph{Vei} does not perform any tree search, rollout simulation, or lookahead during gameplay.
Additionally, a \emph{value head} was added to the model during experimentation, and although it participated in the learning process, it is not used by the agent during gameplay evaluation. The primary goal was to keep the agent policy-based, as value prediction of the game state is primarily beneficial for search-based algorithms, which were not the focus of this work. We decided to leave it as is to avoid losing the benefits achieved during training and to enable future extensions.

\section{Training  }

Our chosen approach to obtaining meaningful weights for the \emph{Vei} network is reinforcement learning using multiple opponents. Starting from a completely random opponent, we gradually increase the difficulty until we reach advanced search-based algorithms such as BeamSearch or MCTS. As the \emph{Scripts of Tribute} library includes a diverse set of built-in agents with varying skill levels, we can use it to improve learning efficiency while still using the self-play method. 
At the later phase of training, the current and previous versions of \textit{Vei} were also added to the pool of opponents, from which the opponent for the current match was chosen randomly.

\begin{table*}[htbp]
\centering
\caption{Selected PPO hyperparameters used for training the \emph{Vei} agent}
\label{tab:ppo_hyperparams}
\begin{tabular}{|l|l|p{10cm}|}
\hline
\textbf{Parameter} & \textbf{Value} & \textbf{Description} \\
\hline
Batch size (\texttt{BATCH}) & 1024 & Number of training samples per PPO update. \\
Epochs per update (\texttt{EPOCHS}) & 4 & Number of passes over the batch per PPO update. \\
Learning rate (VeiNet) & $5 \times 10^{-6}$ & Adam optimizer LR for \texttt{VeiNet}. \\
Learning rate (move encoder) & $2.5 \times 10^{-5}$ & Adam optimizer LR for \texttt{MoveEncoder}. \\
PPO clip ($\epsilon$) & 0.2 & Policy and value function ratio clipping to limit destructive policy updates. \\
KL target & 0.03 & Target KL divergence. \\
Entropy coefficient & 0.02 & Weight for exploration. \\
Gradient clipping & 1.0 & Gradient clip to improve training stability. \\
Discount factor ($\gamma$) & 1.0 & No temporal discounting, as each move can equally contribute to the final outcome. \\
\hline
\end{tabular}
\end{table*}

\subsection{Environment schema}
As Tales of Tribute is a complex game with a wide range of game states, our model requires substantial training time to reach a satisfactory level of performance. To ensure stable and efficient learning, we built a custom training pipeline that uses multiprocessing. The system separates the responsibilities of playing the games and updating the model's weights into independent processes, enabling parallel execution and better utilization of computational resources.

The entire system is divided into four modules:
\begin{itemize}
    \item \emph{Worker Launcher} -- manages and spawns worker processes, each one performs one match %
    \item \emph{Self-Play Worker} -- runs one game with \emph{Vei} against an opponent selected from the defined pool of agents. %
    \item \emph{Training Module} -- collects replay data and performs PPO learning. After collecting enough data, it runs a fixed number of training epochs and saves updated model weights. %
    \item \emph{Evaluation Module} -- benchmarks current model against a defined pool of agents. This module is periodically executed after every \( 10 \) weight updates. %
\end{itemize}

The implemented system supports interruption and safe resumption, allowing users to stop execution at any point -- whether to modify the environment and parameters or to shut down the machine -- and safely resume training and evaluation from the last saved state.

\subsection{Reward function}
The base reward is based on the game's outcome: +1 for a win, -1 for a loss. This signal is further adjusted with domain-specific heuristics to improve learning. Among these adjustments are:
\begin{itemize}
    \item \emph{Dominant deck bonus} -- if the agent's deck is dominated by a deck we defined as strong during data analysis, a bonus of 0.3 is added,
    \item \emph{Prestige difference} -- a normalized difference of prestige for both players is added to the reward to better reflect the outcome of the match,
    \item \emph{Patron victory bonus} -- if the game ends due to the favor of all patrons towards one player, a bonus of ±0.3 is applied, depending on whether \emph{Vei} won or not.
\end{itemize}

In order to guide the model towards better moves and to increase convergence, we applied \emph{reward shaping} techniques \cite{ng1999shaping}. Each move performed by \emph{Vei} during the game receives a small shaping bonus or penalty, depending on the context:
\begin{itemize}
    \item If \emph{Vei} ended turn early, while still having 
    non-combat actions, a \emph{turn penalty} of -0.01 is applied.
    \item Each proactive action, like playing a card, buying a card, or using a patron power, is rewarded with a 0.004 bonus.
    \item If the agent's coins, prestige, or power values rise significantly after a move (assuming it was done by a combo), small bonuses are added: 0.05 for each resource type.
    \item Playing and buying a strong card, based on \emph{Weighted Win Rate}, are rewarded with a bonus of 0.2.
\end{itemize}

\subsection{Learning process}
The training loop is implemented following the Proximal Policy Optimization (PPO) \cite{DBLP:journals/corr/SchulmanWDRK17} algorithm with clipped policy and values losses. Each training batch is constructed from game replays generated by self-play workers and saved in JSONL format. These logs contain information about game state, legal moves, output of the model, and index of the move chosen. The agent is trained to optimize a composite loss function consisting of policy loss, clipped value loss, entropy bonus, and adaptive KL penalty.

The KL divergence between the old and current policy is approximated using the sample-based estimator.

\begin{equation}
\widehat{D}_{\text{KL}} \approx \log \pi_{\text{old}}(a_t \mid s_t) - \log \pi_{\text{new}}(a_t \mid s_t)
\end{equation}

This estimator is commonly used in practical PPO implementations~\cite{spinningup2018}, as it is computationally efficient and does not require full access to the policies' distributions. 

State representations and actions are passed through a neural network composed of a \emph{VeiNet} and a move encoder. The optimizer applies different learning rates to each component to stabilize training. Every few updates, new weights are saved to disk, and various statistics, such as the reward mean, KL divergence, entropy, and loss, are logged to a CSV file and to standard output for inspection.

To ensure training stability, PPO clipping thresholds are set to 0.2, the KL penalty coefficient is adaptively adjusted to maintain a target KL divergence of 0.03, and entropy regularization is used to encourage exploration. The values of all important parameters are listed in Table~\ref{tab:ppo_hyperparams}. The training script supports continuous learning and fault tolerance.

\section{Results }
The training process took approximately 150 hours in total. All experiments were done on a local machine equipped with an NVIDIA RTX 3060 Ti (12 GB VRAM), AMD Ryzen 7 5800X, and 32 GB RAM. 

After training, the \emph{Vei} agent was evaluated against a set of agents picked for benchmarking. This set was the same as the one used during training to track progress; thus, it included simple baselines such as \emph{RandomBotWithoutEndTurn} and \emph{MaxPrestigeBot}. Harder challenges are posed by built-in agents like \emph{DecisionTreeBot}, \emph{BeamSearchBot}, and \emph{MCTSBot}, which use different techniques, but all play at a similar level, being the strongest agents provided by the \emph{Scripts of Tribute} package.
As the strongest benchmark, we selected the \emph{SOISMCTS} bot that was submitted for the \emph{Tales of Tribute AI Competition 2024}, which achieved third place with solid performance. 
Results of our evaluation are summarized in Table~\ref{tab:vei_vs_lashmet}, where we compare our approach with ToT-BoT \cite{lashmet2025training}, the only other pure network-based agent.

\begin{table}[h]
\centering
\begin{tabular}{lcc}
\toprule
\textbf{Opponent} & ToT-BoT (\!\!\cite{lashmet2025training}) & \textbf{\emph{Vei} (ours)} \\
\midrule
RandomWithoutEndTurnBot & 100.0 & 100.0 \\
MaxPrestigeBot          & 84.4$\pm2.25$  & \textbf{96.0$\pm1.22$} \\
DecisionTreeBot         & 40.0$\pm3.04$  & \textbf{77.0$\pm2.61$} \\
BeamSearchBot           & 41.0$\pm3.05$  & \textbf{72.0$\pm2.78$} \\
MCTSBot                 & 41.0$\pm3.05$  & \textbf{67.0$\pm2.92$} \\
SOISMCTS                & 24.36$\dagger$    & \textbf{50.0$\pm3.10$} \\
\bottomrule
\end{tabular}
\caption{Comparison of win rates (\%) between our agent \emph{Vei} and the neural agent proposed by Lashmet and Dockhorn~\cite{lashmet2025training}. Each matchup consisted of 1000 games (500 on each side). 95\% confidence intervals reported. Results marked as $\dagger$ are from the TOTAIC 2024 results. }
\label{tab:vei_vs_lashmet}
\end{table}

While both agents perform well against simpler baselines, \emph{Vei} maintains significantly higher win rates against search-based bots. Worth noting is the fact that \emph{Vei} appears to perform on par with the bronze medalist of the \emph{Tales of Tribute AI Competition} from 2024.

\section{Conclusions  }

The main contributions of this paper are threefold. First, we introduce VeiNet, a transformer-based architecture for representing Tales of Tribute game states and scoring legal actions. Second, we present a reinforcement learning pipeline based on parallel game generation and PPO training against an opponent pool. Third, we provide an empirical analysis of card and deck statistics, including \textit{Weighted Win Rate} and dominant-deck trends, and show how these features can be used to support learning.

Our agent encodes different parts of the game state as separate tokens and scores legal moves through dot-product interaction between the state representation and learned move embeddings. This design allows the model to reason over variable-size card zones, scalar resources, and patron states. 
The agent is not complemented by search, using only the policy network, and our experimental results show that it outperforms previously published neural-network-based agent, and achieves competitive performance against strong search-based agents. 
Note, however, that TOTAIC editions may differ in available decks, card balance, and engine versions; thus, we do not claim direct comparability with agents submitted under different competition settings.

Several limitations of this work should be acknowledged. The first thing worth mentioning is the lack of an ablation study, as the computational cost of such experiments was too high for the time and hardware constraints set for this project. 
Another limitation is the lack of a deeper interpretability analysis of the \emph{VeiNet} network. %

Future improvements could also address the playing strength by complementing NN-based evaluation with search. This could be extended towards an AlphaZero-style MCTS approach, a well-known method in various games \cite{silver2017mastering}. However, due to the gameplay time constraints, it will also introduce the issue of balancing network size vs search time.

\bibliographystyle{IEEEtran}
\bibliography{bibliography}

\end{document}